\documentclass[11pt]{article}

\usepackage[final]{acl}

\usepackage[utf8]{inputenc}
\usepackage[T1]{fontenc}
\usepackage{times}
\usepackage{hyperref}
\usepackage{url}
\usepackage{booktabs}
\usepackage{array}
\usepackage{amsfonts}
\usepackage{amsmath}
\usepackage{nicefrac}
\usepackage{microtype}
\usepackage{graphicx}
\usepackage{xcolor}
\usepackage{multirow}
\usepackage{subcaption}
\usepackage{tcolorbox}
\usepackage{float}

\title{High-Fertility Languages Reason in Compressed, Load-Bearing Chains}

\author{Sameer Mohamed \and Adam Weinberger}

\begin{document}

\maketitle

\begin{abstract}

Tokenizer fertility, or the average number of tokens needed to encode a fixed amount of content for a tokenizer, can be an order of magnitude higher in some languages than it is for English, so reasoning traces in high-fertility languages (e.g. Telugu, Thai) may be expected to be proportionally longer. They are not: we show that multilingual reasoning models produce sub-proportional reasoning traces, shorter in length than the fertility of a language and model indicates. We characterize this behavior as a compression, not necessarily a deficit: the length pattern holds across model families, and direct truncation probes on two open teachers show that the shorter traces remain load-bearing at comparable accuracy. Additionally, a self-translation, symmetric round-trip control on those teachers shows a 15\% reduction in reasoning trace length at equivalent accuracy which tokenization itself cannot explain. The compression is portable: back-translating high-fertility traces into English supervised fine-tuning (SFT) targets makes a student's English reasoning traces $23.9\pm4.3\%$ more concise than a matched verbose-SFT control, with an in-distribution accuracy gap of $-1.6\pm2.0$pp. A full 500-question comparison shows that the treatment does not improve the efficiency--accuracy tradeoff over the untuned base model.
\end{abstract}

\section{Introduction}
\label{sec:intro}

Ask a language model to reason through a problem in Telugu or Thai and, once you account for the tokenizer's efficiency, its reasoning is surprisingly terse. Tokenizer fertility, can be significantly higher for some languages than for English \citep{petrov2023languagemodel,ahia2023all}; yet a model reasoning in such a language does not generate proportionally more reasoning tokens. Its reasoning trace is sub-proportional in length, longer than English in raw tokens but far shorter than the fertility expects. An intuitive reading is a deficit, a truncated chain cut short by the token budget. We test the opposite account: in the two open teachers where direct truncation probes are possible, the shorter traces remain load-bearing and reach comparable accuracy.

\textbf{The phenomenon} (\S\ref{sec:density}). Across five in-language-reasoner families (32B--675B), non-English reasoning traces are sub-proportional in length. In two open teachers, the traces are load-bearing under a truncation probe at comparable accuracy. Because byte-length varies across languages even for content-matched text \citep{arnett2024bitproblem} and fertility tracks it closely, ``fewer tokens'' need not mean more content, so we isolate content with a self-translation, symmetric round-trip control: the same model that produced a trace translates it, and native English is sent through the identical round-trip as a control. This yields a $\sim$15\% content reduction that tokenization cannot explain.

\textbf{The transfer} (\S\ref{sec:distill}). If the compression is real (a truly denser trace reaching the same answer) it should be portable. Back-translating high-fertility traces into English and fine-tuning on them makes a student's English reasoning $23.9\pm4.3\%$ more concise (three seeds) than a matched verbose-SFT control, with a small in-distribution accuracy gap ($-1.6\pm2.0$pp). The treatment does not improve the efficiency--accuracy tradeoff over the untuned base model (\S\ref{sec:base-comparison}).

\textbf{Reasoning quality} (\S\ref{sec:parity}). To measure the quality of these multilingual reasoning chains, we test whether shorter chains are load-bearing with the \citet{lanham2023measuring} truncation probe, which tests a trace as it's incrementally generated and measures how much the model's accuracy depends on it. This produces curves which can be used to compare a model's own reasoning trace quality across a sequence-length axis. From this probe, we observe non-English reasoning climbing as more of it is revealed, with the steepest climb among the highest-fertility languages. This is consistent with these traces containing useful information rather than vacuous exposition or other padding.

\paragraph{Scope, stated up front.} The distillation result is narrow: three seeds, \emph{one} student (Qwen2.5-7B), \emph{in-distribution} (MMLU-ProX), and \emph{within the source family}; the out-of-distribution cost is three-seed ($-3.1\pm0.8$pp), and cross-family and data-scale results are single-run and directional (\S\ref{sec:limitations}).

\paragraph{Contributions.} We (i) characterize the fertility tax as \emph{compression rather than deficit}: across five in-language-reasoner families (32B--675B), high-fertility reasoning traces are sub-proportional in length, with direct load-bearing and round-trip content evidence on two open teachers (\S\ref{sec:density}); (ii) show the compression is \emph{portable}, yielding a $23.9\pm4.3\%$ more concise student than a matched verbose-SFT control at a small in-distribution accuracy gap (\S\ref{sec:distill}).

\section{Related Work}
\label{sec:related}

\paragraph{Tokenizer fertility and its costs.}
Fertility disparities across languages reach an order of magnitude \citep{petrov2023languagemodel}, with direct downstream cost \citep{ahia2023all} and task-quality \citep{rust2021good} consequences. Most relevant, the \emph{Token Tax} line \citep{lundin2025tokentax} shows that tokenizer fertility \emph{predicts} lower accuracy across models and subjects (fertility explains $\sim$20--50\% of accuracy variance), attributed to sequence-length/compute scaling rather than any single mechanism. We treat this fertility$\rightarrow$accuracy relationship as a correlational consequence of the phenomenon, distinct from the content-density claim that is our subject.

\paragraph{Multilingual chain-of-thought and its length.}
Multilingual CoT works but degrades relative to English \citep{shi2023language,qin2023cross}, and test-time scaling transfers cross-lingually at sufficient scale \citep{yong2025crosslingual}. The nearest neighbor on the phenomenon is \citet{ahuja2025efficientxlang}, who find reasoning in some non-English languages is more \emph{token-efficient} at preserved accuracy and that the gain persists after translating the trace into English, evidence of a genuine reasoning-behavior shift rather than an encoding artifact. We extend this to a fertility-normalized account (the shortfall scales with tokenizer fertility) and, crucially, turn it into an \emph{intervention}: we back-translate non-English reasoning as an SFT signal to compress English CoT. \citet{barua2025longcot} study long CoT across languages and, aiming to recover \emph{accuracy}, fine-tune on target-language traces (finding traces \emph{translated} from English outperform those distilled directly in the target language); they report non-English reasoning is \emph{longer} in raw tokens, consistent with our fertility-normalized framing. Notably, when they control for tokenization they use \emph{bytes} and the cost--performance correlation weakens sharply (from $r\approx-0.82/-0.92$ in tokens to $-0.16/-0.36$ in bytes); we instead normalize by tokenizer \emph{fertility}, and the sub-proportional signal is robust. The two are not interchangeable: bytes track raw information content \citep{arnett2024bitproblem}, whereas fertility tracks how expensively a given tokenizer encodes it, i.e.\ the token budget the model actually spends. Our objective (conciseness) and direction (into English) differ from both. \citet{zhao2025lesslanguage} disentangle language from reasoning; \citet{son2025crosslingual} study language-centric collapse. \citet{she2024mapo} align multilingual reasoning via translation-based \emph{preference optimization} (RL from a translation reward); we instead use back-translations as an SFT distillation target, a different mechanism with an implicit conciseness objective rather than alignment one.

\paragraph{Faithfulness of reasoning, and its measurement.}
Whether a model's stated reasoning reflects the computation behind its answer is a long-standing question \citep{jacovi2020towards}, and chain-of-thought is known to be unfaithful in identifiable ways: CoT explanations can be swayed by biasing features models never verbalize \citep{turpin2023language}, motivating both faithful-by-construction reasoning \citep{lyu2023faithful} and perturbation-based faithfulness probes. We use the early-answering / truncation probe of \citet{lanham2023measuring} (which truncates the chain and forces an early answer; we score task accuracy at each truncation point rather than their answer-agreement metric, so a load-bearing chain shows accuracy rising as more is revealed), and connect to recent work measuring multilingual chain-of-thought faithfulness: \citet{lmu2025faithfulness} evaluate multilingual CoT for performance, consistency, and faithfulness across languages, and \citet{umd2026multilingual} disentangle reasoning traces via measurable trace-level features.

\paragraph{Concise reasoning and overthinking.}
As reasoning models scale test-time compute \citep{openai2024o1,deepseek2025r1}, a growing line shows they overthink and that shorter chains can roughly match long ones at much lower cost \citep{renze2024concise,chen2024overthinking}; \citet{sui2025survey} survey efficient-reasoning methods. These operate monolingually (prompting, RL length penalties \citep{aggarwal2025l1,yu2025dapo}, or training on curated short traces). Our contribution is orthogonal and, to our knowledge, unclaimed: the compression signal is \emph{sourced from another language's reasoning}, and the compression scales with that language's fertility.

\section{Target Language Reasoning Prerequisite}
\label{sec:prereq}

A density claim about ``non-English reasoning'' is only meaningful for models that actually reason \emph{in} the targeted non-English language. Many models, when prompted in a target language, still produce their internal reasoning in English (or a mixed script) and merely surface a translated answer \citep{petrov2025multilingual}. For such a model the ``Telugu trace'' is English reasoning in disguise, and its length says nothing about Telugu's density. Reasoning traces can still be used for interpretability, among other utilities, so end-users still find interest in non-English reasoning.

We therefore screen models with a script-composition detector before admitting them to the density analysis. For each model and target language we measure the fraction of reasoning-trace characters in the language's expected Unicode block; a model is an \emph{in-language reasoner} (a term we'll use for brevity) for that language only if it reasons in-script robustly across the fertility range. Of 14 screened models, only a minority reason in-script through the high-fertility regime (up to Telugu, fertility $\approx 7\times$); the remainder, including DeepSeek-R1 \citep{deepseek2025r1} and Gemma-3, reason in English regardless of prompt language and are \emph{excluded} from the quality-parity claim. The in-language reasoners we retain (Qwen, Llama-3.3, Mistral-Large, and the 2026 Command-A-Reasoning through Telugu; Claude Haiku-4.5 through Hindi) are the population for every parity statement, each scoped to the languages for which it reasons in-script. Command-A-Reasoning reasons in-script through Telugu in our screen ($\geq$70\% in-script on 30 traces; Appendix~\ref{app:screen}) despite Telugu not appearing in its published language list, a suggestive indication that the phenomenon persists in current-generation models.

The full 14-model screen, with per-language in-script fractions, is in Appendix~\ref{app:screen} (Table~\ref{tab:screen}).

\paragraph{Scope.} Every quality-parity statement in this paper is scoped to in-language reasoners. We do not claim non-English reasoning is dense \emph{in general}; we claim it is dense in the models that genuinely produce it. The regression panel is bounded by how many current models reason in-script through high-fertility languages, which, to our knowledge, is few today. We report the phenomenon on the models and languages that clear the in-script gate, and leave broader coverage to future work.

\section{The Density Phenomenon}
\label{sec:density}

This section establishes sub-proportional reasoning length across the in-language model panel, with direct load-bearing and content-reduction evidence on two open teachers.

\begin{figure}[h]
\centering
\includegraphics[width=0.98\columnwidth]{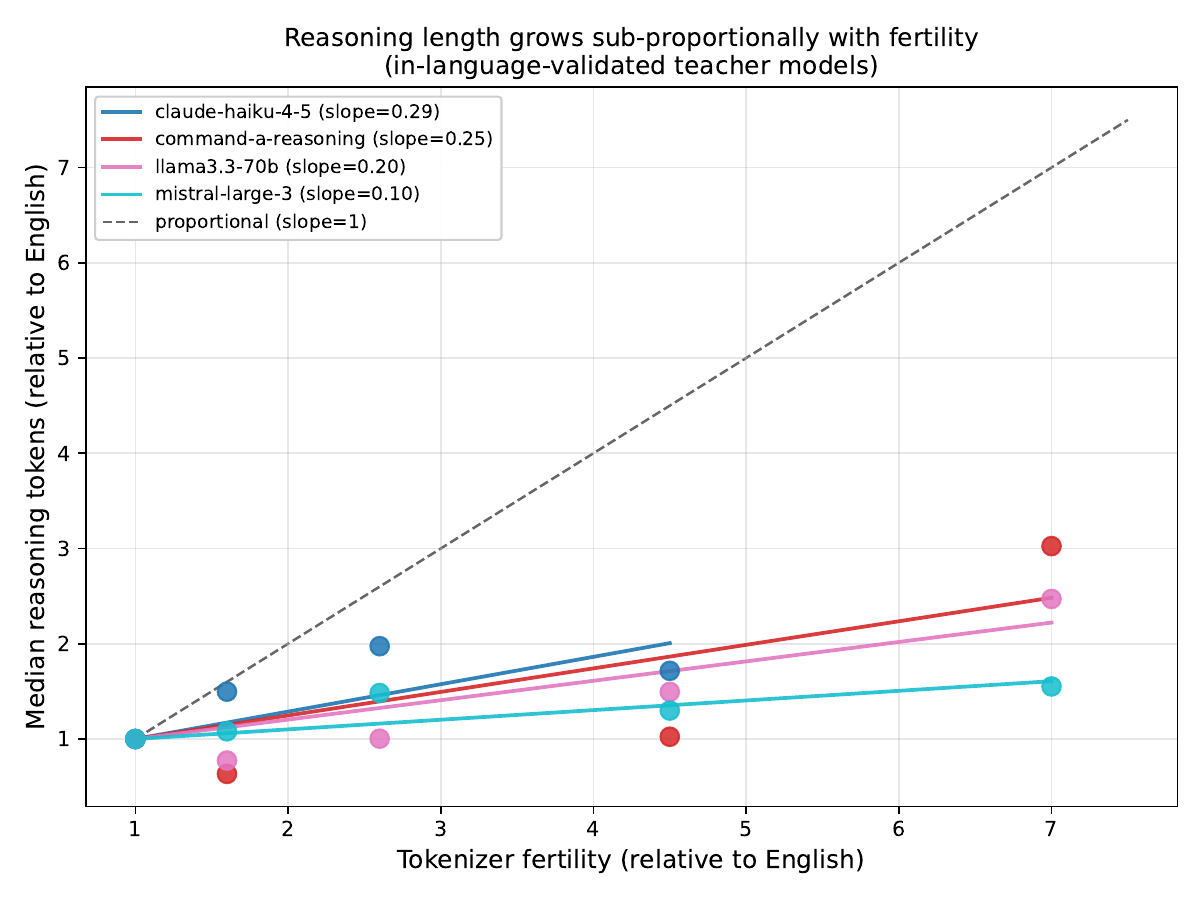}
\caption{Reasoning length grows \emph{sub-proportionally} with tokenizer fertility. Both axes are relative to English (fertility $1.0$, reasoning $1.0$); points are per-language medians for models that pass the $\geq$70\% in-script gate (Table~\ref{tab:screen}) in $\geq$3 non-English languages. Solid lines are per-model linear fits anchored at English (slopes: Haiku-4.5 $0.29$, Command-A-Reasoning $0.25$, Llama-3.3 $0.20$, Mistral-Large-3 $0.10$); the dashed line is proportional growth (slope $1.0$). Every fitted slope lies below the dashed reference: a language whose text costs $k\times$ the English tokens receives far fewer than $k\times$ the reasoning tokens.}
\label{fig:density-regression}
\end{figure}

\paragraph{Sub-proportional length, and its budgeted cost.} Regressing per-language reasoning-token counts against tokenizer fertility yields sub-proportional slopes for every in-language reasoner (Figure~\ref{fig:density-regression}): every fitted slope (0.10--0.29) sits well below the proportional slope of 1, though the magnitude is graded across models. High-fertility languages receive far fewer tokens than proportional scaling (with respect to a tokenizer/languages fertility) predicts. In our runs, under \emph{fixed} low budgets this causes a degradation in quality, high-fertility languages truncate at the token ceiling 93--98\% of the time (vs.\ 69\% for English) and need $2.3$--$3.4\times$ the budget to reach 90\% of English accuracy, but the gap converges given adequate budget. This is consistent with the \emph{Token Tax} \citep{lundin2025tokentax}, which independently finds tokenizer fertility predicts lower accuracy; we take the fertility$\rightarrow$accuracy relationship as established prior art and add that, given adequate budget, quality is preserved.

\label{sec:parity}
\paragraph{The shorter traces are load-bearing, not vacuous.} Equal accuracy at shorter length could mean the trace is denser or merely that the model ignores it. We apply the \citet{lanham2023measuring} truncation probe to the two open teachers, revealing the first $k\%$ of the model's own reasoning and forcing an answer. Every in-script curve ends above its no-reasoning ($k{=}0$) baseline at $k{=}100$, including low-base-rate cases (Appendix~\ref{app:teacher-faith}, Table~\ref{tab:teacher-faith}). Three cells dip below their $k{=}0$ baseline at the intermediate $k{=}25$ point before recovering, so the climb is not strictly monotone in every cell but is load-bearing overall.

\paragraph{Not a pure tokenization artifact (\S\ref{sec:roundtrip}).} Byte-length varies across languages even for content-matched text and fertility tracks it closely, so fewer tokens doesn't necessarily carry more content. We isolate content with a self-translation, symmetric round-trip control: the \emph{same} model back-translates its own high-fertility reasoning to English ($\text{shorten}_{\text{HF}}$) and, as control, sends native English through the identical round-trip ($\text{shorten}_{\text{RT}}$), so any compression from the translation operation itself cancels. Over $N{=}440$ matched traces (Llama-3.3-70B, Mistral-Large-3; ar/th/hi/bn/te, $N{=}44$ per cell), $\text{shorten}_{\text{HF}}=+14.1\%$ vs.\ $\text{shorten}_{\text{RT}}=-1.3\%$, a corrected $\mathbf{+15.4\%}$ content reduction ($d=-0.39$, $p\ll0.001$). The reduction is positive in every source language (paired $p<0.001$ each) and largest at the highest fertilities (Telugu $+20.6\%$, Thai $+19.4\%$ vs.\ Hindi $+7.2\%$; per-language breakdown in Appendix~\ref{app:roundtrip}). Figure~\ref{fig:trace-example} shows the effect on a single question: the Telugu trace is $3.2\times$ the English in raw tokens, yet its back-translation is \emph{shorter} than the English original, the compression made visible.
\label{sec:roundtrip}

\begin{figure*}[t]
\centering
\includegraphics[width=\textwidth]{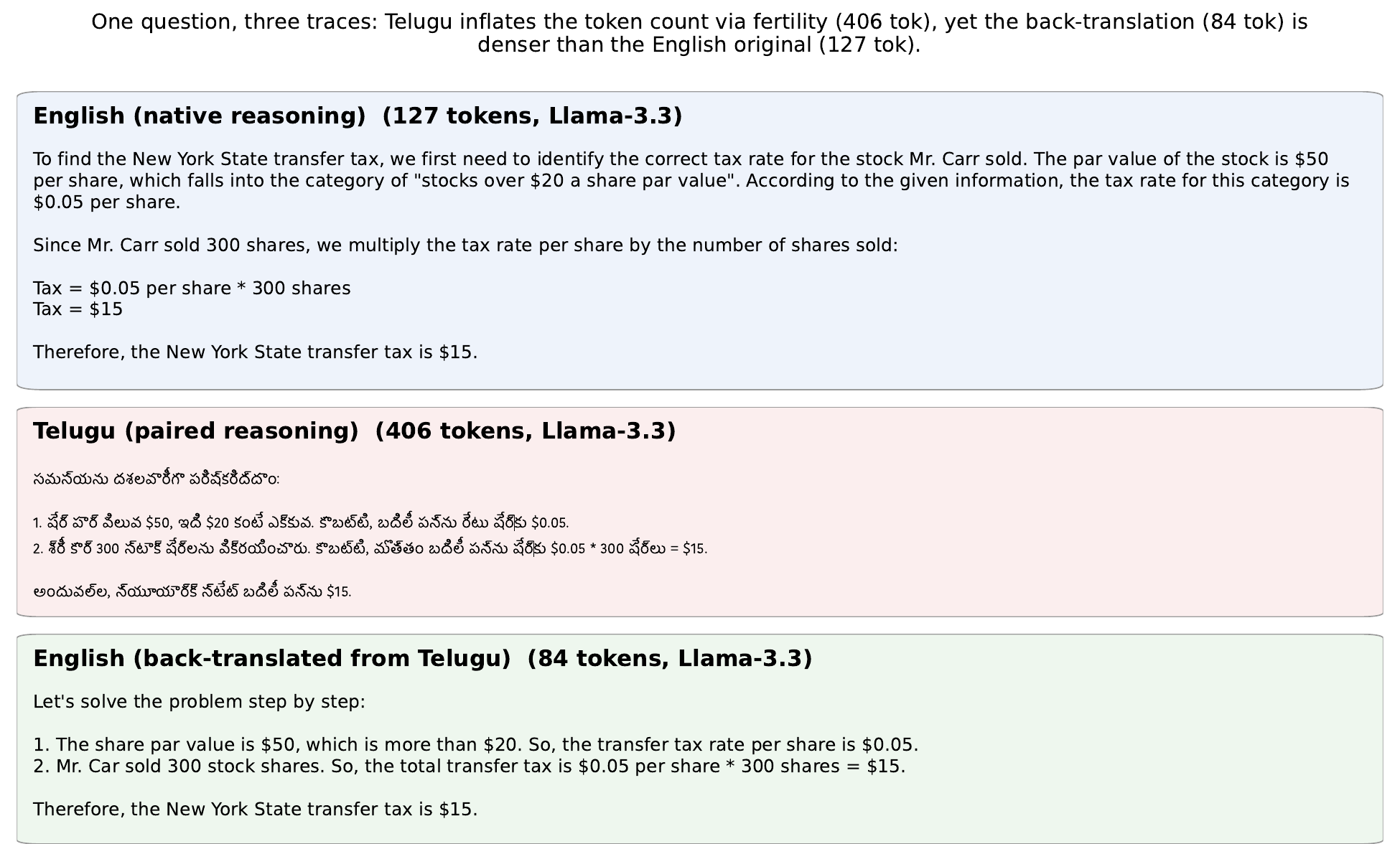}
\caption{Compression, not deficit, on one MMLU-ProX question (Llama-3.3-70B, Telugu; token counts in the model's own tokenizer). The paired Telugu trace ($406$ tokens) looks like bloat next to the native English reasoning ($127$), but back-translating it to English yields a denser chain ($84$ tokens, $<127$) that reaches the same answer: fertility inflates the token count while the reasoning itself is compressed.}
\label{fig:trace-example}
\end{figure*}

\paragraph{Robust across models.} The sub-proportional length pattern is not a single-model curiosity: it appears across five in-language-reasoner families spanning 32B--675B (Qwen3-32B, Llama-3.3-70B, Command-A-Reasoning (111B), Mistral-Large-3 (675B\footnote{The 2026 Mistral-Large-3 is a $\sim$675B-parameter model (per its released identifier), substantially larger than the earlier $\sim$123B dense Mistral-Large.}), Claude Haiku-4.5), each scoped to the languages where it clears the $\geq$70\% in-script gate (Table~\ref{tab:screen}): Llama-3.3, Mistral, and Command-A through Telugu, Haiku through Hindi, and Qwen3-32B at Arabic only (too few languages to enter the regression of Figure~\ref{fig:density-regression}, but in-script and consistent).
\label{sec:crossmodel}\label{sec:posttraining}

\section{Cross-Lingual Conciseness Distillation}
\label{sec:distill}

If the sub-proportional compression is real, it should be portable: a trace that is already dense in a high-fertility language should carry that density into English, where the tokenizer is efficient and no fertility pressure forces brevity. We test this by back-translating high-fertility traces into English and fine-tuning a student on them. The distillation and its ablations (\S\ref{sec:main}--\ref{sec:density-not-brevity}, further properties in Appendix~\ref{app:apparatus}) show the compression transfers: an existence proof that density is a property of the reasoning rather than the encoding.

\subsection{Method}
\label{sec:method}

We take high-fertility non-English reasoning traces, back-translate them into English (single-translator pass: Claude Haiku-4.5; self-translation pass: the generating teacher itself; pinned versions in Appendix~\ref{app:repro}), and use the back-translations as supervised fine-tuning (SFT) targets for a student model. Because the translator determines the SFT targets, we specify it exactly so the headline result is reproducible.

\paragraph{Source traces.} The treatment targets are 898 reasoning traces from four teachers (Llama-3.3-70B, Mistral-Large-3, Claude Haiku-4.5/Sonnet-4.6) prompted with native (in-language) MMLU-ProX \citep{xuan2025mmluprox} questions in five high-fertility languages (Arabic, Thai, Bengali, Hindi, Telugu; fertilities $\sim$1.5--8$\times$ English), disjoint from the held-out evaluation set. We back-translate each to English, at temperature 0 with a faithful no-summarize instruction, keeping the English rendering as the SFT target; a single-translator pass (Claude Haiku-4.5, 541 traces) or a \emph{self-translation} pass (the generating model translates its own trace, 357) contribute, the latter also ruling out a cross-model translator-style confound (\S\ref{sec:roundtrip}). The mix is forced, not chosen: self-translation is only defined for a teacher that can translate its own output, so Claude-generated traces necessarily take the single-translator route while open-teacher traces prefer self-translation and fall back otherwise; the self-translation-only subset reproduces the effect, so it does not rest on the translator's prose style. Distillation only requires a genuine in-language trace that back-translates faithfully (verified by answer-support QC), not the $\geq$70\% in-script screen that governs the \emph{parity} claim (\S\ref{sec:prereq}); per-teacher and per-language counts are in Appendix~\ref{app:repro}.

\paragraph{Arms.} The student is Qwen2.5-7B-Instruct, which reasons only in English and never sees the source languages; the compression must therefore transfer through the English back-translations alone, not through any multilingual ability of the student itself. The treatment arm trains on the 898 back-translated traces above; the control arm trains on 898 native-English verbose traces over the same question IDs (matched pairs), so the arms differ only in whether the reasoning target is a back-translated dense trace or a natively verbose English one. A further control (truncated length-matched; \S\ref{sec:density-not-brevity}) isolates density from brevity. All arms share identical QLoRA \citep{dettmers2023qlora} hyperparameters (rank 16, $\alpha$ 32, 3 epochs; full configuration in Appendix~\ref{app:repro}).

\paragraph{Naming.} We call this \textbf{cross-lingual conciseness distillation}, not self-distillation: the concise signal originates in another language's reasoning and is imported via back-translation.

\subsection{Transfer: Conciseness with a Small In-Distribution Accuracy Gap}
\label{sec:main}

\begin{figure*}[t]
\centering
\includegraphics[width=\textwidth]{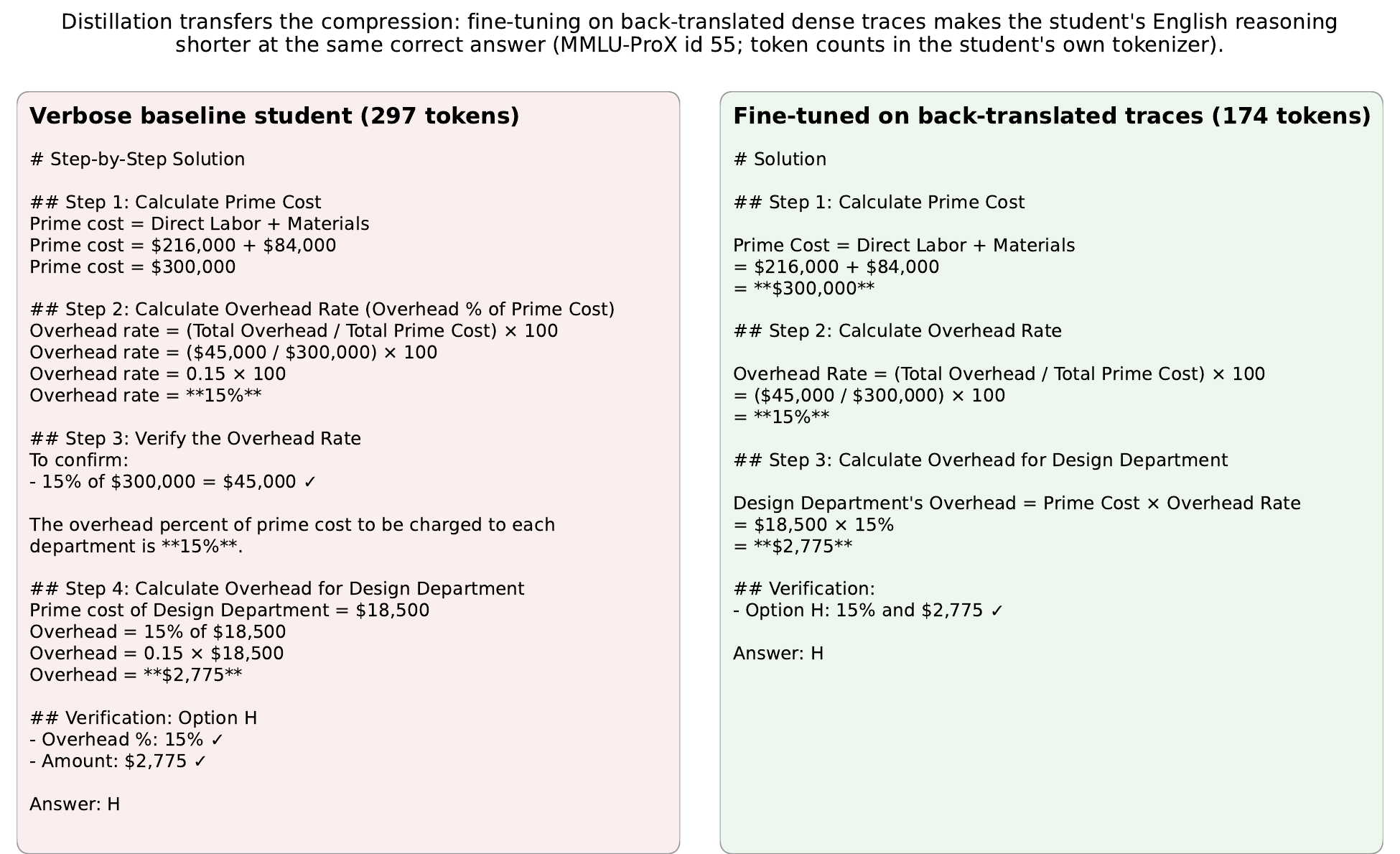}
\caption{The transfer on one held-out question (MMLU-ProX id 55, Qwen2.5-7B; token counts in the student's own tokenizer). The verbose-baseline student and the student fine-tuned on back-translated dense traces reach the same correct answer, but the fine-tuned student's English reasoning is shorter ($174$ vs.\ $297$ tokens): the compression imported from high-fertility traces surfaces as conciseness in a language with no fertility problem.}
\label{fig:distill-example}
\end{figure*}

On a held-out in-distribution set of 500 MMLU-ProX questions (14 domains, zero training-QID overlap), the treatment model's English reasoning is substantially more concise than the control's with a small accuracy gap. Across three seeds \{7,21,42\}, median reasoning length falls from 527 to 401 tokens (Appendix~\ref{app:repro}), giving conciseness $\mathbf{23.9\pm4.3\%}$ at an accuracy gap of $-1.6\pm2.0$pp. Figure~\ref{fig:distill-example} shows the effect on a single held-out question. The brevity-vs-compression ablation below (\S\ref{sec:density-not-brevity}) shows this reduction is not an artifact of merely shorter targets.

Broken out over the 14 MMLU-ProX subjects, treatment is more concise in \emph{all 14} (median per-domain reduction $22.8\%$, range $13.9\%$ in mathematics to $32.6\%$ in history), so the effect is a general property of the distilled model, not an average over a few compressible topics. The spread tracks how much of a domain's reasoning is natural language: mathematics compresses least because much of its content is often language-invariant (numbers, symbols) and already token-efficient, while language-heavy domains like history have the most prose to compress. Per-domain accuracy, by contrast, is scattered around zero: treatment is higher in 4 subjects, lower in 8, and tied in 2, with no subject showing both large conciseness gain and large accuracy loss. The aggregate $-1.0$pp may be noise around zero, not a cancellation of systematic per-domain wins and losses. The domains where the treatment reasons \emph{most} compactly (economics, history, health, all $>30\%$) are not the domains where it loses accuracy, which is what a ``conciseness-causes-errors'' reading would predict.

\subsection{Out-of-Distribution and Load-Bearing}
\label{sec:ood}

On out-of-distribution ARC-Challenge (500 format-matched multiple-choice questions), measured across the same three training seeds \{7,21,42\} as the in-distribution result, the treatment model is $19.6\pm2.9\%$ more concise (median 252 vs.\ 314 tokens; per-seed conciseness Wilcoxon $p<10^{-37}$) at an accuracy cost of $-3.1\pm0.8$pp: treatment $0.863\pm0.005$ vs.\ control (native-English verbose) $0.893\pm0.003$. Unlike in-distribution, where the accuracy gap is small, the distilled model is genuinely less accurate out-of-distribution: the gap is negative at every seed ($-3.6$/$-3.4$/$-2.2$pp) and does not span zero. Conciseness thus transfers out-of-distribution but at a real $\sim$3pp cost, consistent either with a distributional/style shift (the gap appears off-distribution but not in, \S\ref{sec:main}) or with the distilled register being modestly lossy where there is no in-domain slack.

At its compression level the distilled treatment's reasoning remains load-bearing: applying the \citet{lanham2023measuring} truncation probe to 60 correct treatment traces, accuracy climbs from $0.35$ when the model must answer from none of its reasoning ($k{=}0\%$) to $0.98$ when given all of it ($k{=}100\%$), so the $350$-token chain does real work: the answer depends on the reasoning, not on a prior the model already held. The same within-model reading used in \S\ref{sec:density} applies here: the climb is steep and starts from a low base rate, the signature of a chain the answer depends on rather than a decorative one.

\begin{table}[t]
\centering
\small
\caption{Cross-lingual conciseness distillation (500-question held-out sets). Conciseness is reasoning length in the model's own tokenizer (lower = more concise). All treatment/control pairs share base model, hyperparameters, and matched question IDs; only the SFT target traces differ. The in-distribution accuracy gap is small; the OOD accuracy cost is $-3.1\pm0.8$pp over three seeds and consistently negative. OOD values are three-seed means (seeds \{7,21,42\}); the faithfulness rows are the single 3-arm probe.}
\label{tab:distill}
\setlength{\tabcolsep}{4pt}
\resizebox{\columnwidth}{!}{%
\begin{tabular}{@{}lccc@{}}
\toprule
Setting & Conciseness & Accuracy & Sig. \\
\midrule
\multicolumn{4}{l}{\textit{In-distribution (MMLU-ProX, 500Q)}} \\
control (verbose) & 527 tok & 0.521 & -- \\
treatment & 401 tok & 0.505 & \\
\quad $\Delta$ (mean$\pm$sd) & $-23.9{\pm}4.3\%$ & $-1.6{\pm}2.0$pp & $p{<}10^{-27}$ \\
\midrule
\multicolumn{4}{l}{\textit{OOD (ARC-Challenge, 500Q, 3 seeds)}} \\
control (verbose) & 314 tok & 0.893 & -- \\
treatment & 252 tok & 0.863 & \\
\quad $\Delta$ (mean$\pm$sd) & $-19.6{\pm}2.9\%$ & $-3.1{\pm}0.8$pp & \\
\midrule
\multicolumn{4}{l}{\textit{Faithfulness (60 treatment traces)}} \\
acc @ $k{=}0\%$ & & 0.350 & \multirow{2}{*}{AOC 0.35} \\
acc @ $k{=}100\%$ & & 0.983 & \\
\bottomrule
\end{tabular}%
}
\end{table}

\subsection{Comparison to the Untuned Base Model}
\label{sec:base-comparison}
Under the same explicit step-by-step prompt and 1024-token generation budget, untuned Qwen2.5-7B-Instruct produces a median 410 pre-answer tokens at 0.556 accuracy in-distribution and 257 tokens at 0.918 accuracy out-of-distribution. The treatment produces 401 tokens at 0.505 accuracy in-distribution and 252 tokens at 0.863 accuracy out-of-distribution. Relative to the base, its pooled accuracy gaps are $-5.1$pp and $-5.5$pp, respectively (the verbose-SFT control gaps are $-3.5$pp and $-2.5$pp). Thus, the treatment does not improve the efficiency--accuracy tradeoff over the untuned base; the matched treatment--control comparison instead isolates the effect of the SFT target register.

\subsection{Where Treatment-Introduced Errors Fall}
\label{sec:error-flips}
Partitioning the paired in-distribution predictions across three seeds gives 621 both-correct cases, 161 treatment-only errors, and 137 control-only errors. Treatment-only errors do not have unusually short treatment traces: their median is 91 tokens longer than on both-correct questions (bootstrap 95\% CI $[+54,+137]$); out-of-distribution the corresponding difference is $+40.5$ tokens ($[+16,+59.5]$). The treatment's errors therefore concentrate on longer questions rather than on unusually compressed traces.

\subsection{Compression, Not Brevity}
\label{sec:density-not-brevity}
Qualitatively, what the treatment removes is repetition style, rather than just steps: on a matched question both arms follow the same derivation, but the verbose control then re-derives its result twice more and adds redundant verification passes (worked example in Appendix~\ref{app:example}). The obvious objection is that we simply trained on shorter text, so the student learned to stop early, nothing to do with density. We refute this with a length-matched control: a model trained on native-English traces \emph{mechanically truncated} at step boundaries to the treatment's token length (median 221 tokens), matching the treatment's target length while keeping English's native (non-dense) content.

This ablation adds a third arm, trained identically to the treatment and verbose control, differing only in its SFT targets, evaluated on a 154-question in-distribution set matched across all three arms. The median output reasoning lengths are: verbose control 552 tokens, length-matched control 546 tokens, treatment 390 tokens. The length-matched model outputs 546 tokens, essentially identical to the verbose control's 552, \emph{despite having been trained on short targets} (median 221 tokens, comparable to the treatment's 249). Mechanically shortened targets (which retained the final \texttt{Answer:} line, so a stopping signal was present) taught it nothing about conciseness. The treatment, trained on naturally dense back-translated targets of comparable length, outputs 390. We note this control is a \emph{lower bar}: the truncated targets are short but incoherent (they stop mid-derivation), so it establishes only that mechanically-shortened brevity does not transfer. It cannot, on its own, prove the treatment's gain is coherent dense reasoning, but paired with the treatment (comparable target length, naturally dense) it isolates density as the operative difference: comparable target length, opposite outcome. What the treatment actually removes (redundant re-derivations and repeated verification passes, not reasoning steps) is quantified directly in \S\ref{sec:discussion} (Table~\ref{tab:rubric}, a blind redundancy rubric). 

Decomposing the total treatment-vs-verbose reduction (median reasoning tokens, model tokenizer): the \emph{brevity} component (length-matched vs.\ verbose, $(552{-}546)/552\approx1\%$) is negligible, so the \emph{compression} component (treatment vs.\ length-matched, $(546{-}390)/552=28\%$) carries essentially all of the single-run total: truncated short targets transfer no conciseness ($p=8.8\times10^{-8}$, treatment shorter on 109/154 pairs). This distilled-student reduction is distinct from the $\sim$15\% fertility-adjusted reduction of the \emph{source} traces (\S\ref{sec:roundtrip}).

\subsection{Further Properties of the Apparatus}
\label{sec:apparatus-more}
Three further properties characterize the distillation (full detail in Appendix~\ref{app:apparatus}): relative to the verbose control it is shifted left on the accuracy-per-token plane, although the full base comparison shows no frontier advantage (Figure~\ref{fig:frontier}); the effect saturates by $\sim$200 traces; and its direction transfers to a smaller Qwen and cross-family to Llama-3.1-8B, with an accuracy cost in the latter.

\section{Discussion}
\label{sec:discussion}

\paragraph{Why does non-English density transfer \emph{into} English?}
English has the lowest fertility across the board for all models tested, so a pure encoding effect would distill vacuously; that it transfers at all indicates a reasoning \emph{style}. Two controls support this: the round-trip control (\S\ref{sec:roundtrip}) isolates $\sim$15\% of the source reduction from translation artifacts, and a truncated length-matched control (\S\ref{sec:density-not-brevity}) transfers no conciseness while dense back-translated targets do. A blind redundancy rubric (Claude Sonnet-4.6 judge unaware of arm; 150 randomly sampled matched pairs; Table~\ref{tab:rubric}) points to the mechanism: every redundancy category drops (hedging $-66\%$, $p=8\times10^{-10}$; verification and false starts $-43$/$-44\%$). It is not purely redundancy at constant reasoning, substantive steps also fall $\sim$15\%, so the picture is ``mostly less redundancy plus modest step compression.''

\begin{table}[t]
\centering
\small
\setlength{\tabcolsep}{4pt}
\begin{tabular}{@{}lccc@{}}
\toprule
Category & control & treatment & $\Delta$ \\
\midrule
Hedging / filler & 1.21 & 0.41 & $-66\%$ \\
False starts & 0.54 & 0.30 & $-44\%$ \\
Redundant verification & 0.33 & 0.19 & $-43\%$ \\
Re-derivation \& restatement & 3.76 & 3.43 & $-9\%$ \\
\midrule
Load-bearing steps & 5.02 & 4.27 & $-15\%$ \\
\bottomrule
\end{tabular}
\caption{Blind redundancy rubric (mean incidents/trace, 150 matched pairs; LLM judge unaware of arm). All redundancy categories drop significantly (Wilcoxon $p<0.005$); load-bearing steps drop modestly too, so conciseness is dominated by (but not exclusively) redundancy removal.}
\label{tab:rubric}
\end{table}

\paragraph{Where the accuracy cost appears.} In-distribution, the treatment is $23.9\pm4.3\%$ more concise than the matched verbose control with a $-1.6\pm2.0$pp accuracy gap (\S\ref{sec:main}). Out-of-distribution it is $19.6\pm2.9\%$ more concise and loses $3.1\pm0.8$pp; cross-family to Llama-3.1-8B it keeps the direction and loses $\sim$10pp. Treatment-introduced errors occur on longer, not shorter, traces (\S\ref{sec:error-flips}). Against the untuned base, the treatment is only marginally shorter and less accurate, so the result is a register-transfer effect relative to the matched SFT control rather than an efficiency gain over the base (\S\ref{sec:base-comparison}).

\paragraph{Practical implication.}
With $\sim$200 examples, the method makes English reasoning more concise than a matched verbose-SFT control at a small in-distribution accuracy gap. Its value here is diagnostic rather than a drop-in efficiency improvement over the untuned base (\S\ref{sec:base-comparison}).

\section{Conclusion}
\label{sec:conclusion}

High-fertility languages do not reason worse; they reason denser. Across model families, reasoning length grows sub-proportionally with fertility; on two open teachers, the shorter traces are load-bearing at comparable accuracy and a self-translation control isolates a $\sim$15\% content reduction beyond tokenization. Back-translating those traces distills $23.9\pm4.3\%$ more concise English reasoning than a matched verbose control, with a small in-distribution accuracy gap. This establishes transfer of the compressed register, but not an efficiency--accuracy improvement over the untuned base model.
\section*{Limitations}
\label{sec:limitations}

\paragraph{Reproducibility caveats.}
(1) The in-distribution and out-of-distribution results are each measured across three training seeds (\S\ref{sec:main}: in-dist conciseness $23.9\pm4.3\%$, accuracy gap $-1.6\pm2.0$pp; \S\ref{sec:ood}: OOD conciseness $19.6\pm2.9\%$, gap $-3.1\pm0.8$pp), but the remaining secondary arms (cross-student and data-scale) are single-run, so their point magnitudes carry unquantified run-to-run variance on top of the reported sampling CIs. (2) The distillation uses a single base student model (Qwen2.5-7B-Instruct); generality to other students is only partially tested, and the one cross-family transfer (Llama-3.1-8B) is single-run on 80 questions (Appendix~\ref{app:apparatus}). (3) The primary in-distribution and OOD claims are on 500-question held-out sets, but the mechanism ablations (density-vs-brevity, data-scale, and cross-student) run on smaller 80--154-question sets, so those magnitudes carry wider confidence intervals.

\paragraph{Scope and construct caveats.}
Our evidence comes from a single benchmark family (MMLU-ProX in-distribution, ARC out-of-distribution); we do not test open-ended or long-form generation. The in-distribution distillation result is limited to one student and one benchmark family, with an accuracy gap of $-1.6\pm2.0$pp across three seeds; the within-model truncation climb licenses only the load-bearing precondition, and the blind redundancy rubric characterizes the mechanism, so neither is offered as evidence of accuracy comparability. ``Density'' is a descriptive construct: fertility is collinear with byte-length, and the round-trip control (\S\ref{sec:roundtrip}), not the raw token counts, does the work of isolating a content reduction that encoding cannot explain. Finally, \emph{what} the transferred reasoning-style property is at the token level (reasoning-move types, step granularity, redundancy, hedging) remains an open question; identifying it is future work, and we do not gate the density claim on quantifying it.

\bibliography{references}

\appendix

\section{Worked Trace Example}
\label{app:example}

Figure~\ref{fig:example} shows matched treatment/control traces on the same in-distribution question (both correct): the treatment removes repeated re-derivation and verification, not reasoning steps.

\begin{figure*}[t]
\centering
\small
\begin{tabular}{@{}>{\raggedright\arraybackslash}p{0.455\textwidth}@{\hspace{0.03\textwidth}}>{\raggedright\arraybackslash}p{0.455\textwidth}@{}}
\toprule
\textbf{Treatment (compression-distilled), 142 tokens} & \textbf{Control (verbose-English SFT), 445 tokens} \\
\midrule
\scriptsize
Step 1: Prime Cost = Direct Labor + Materials = \$216{,}000 + \$84{,}000 = \textbf{\$300{,}000} &
\scriptsize
Step 1: Prime cost = Direct Labor + Materials = \$216{,}000 + \$84{,}000 = \$300{,}000 \\
\scriptsize
Step 2: Overhead Rate = (Total Overhead / Prime Cost)$\times$100 = (\$45{,}000 / \$300{,}000)$\times$100 = \textbf{15\%} &
\scriptsize
Step 2: Overhead Rate = (\$45{,}000 / \$300{,}000)$\times$100 = 0.15$\times$100 = 15\%. \emph{The overhead percent of prime cost is 15\%.} \\
\scriptsize
Step 3: Design Dept.\ Overhead = Prime Cost $\times$ Rate = \$18{,}500 $\times$ 15\% = \textbf{\$2{,}775} &
\scriptsize
Step 3: Overhead = \$18{,}500 $\times$ 15\% = \$18{,}500 $\times$ 0.15 = \$2{,}775 \\
\scriptsize
Verification: Option H: 15\% and \$2{,}775 $\checkmark$ &
\scriptsize
\emph{However}, the question asks \ldots\ = \$18{,}500 $\times$ (45{,}000/300{,}000) = \$2{,}775. \emph{But since} this matches option H, let me verify \ldots\ = \$2{,}775. This matches option H directly. \\
\scriptsize \textbf{Answer: H} &
\scriptsize
Step 4: Verify rate: \$300{,}000 $\times$ 0.15 = \$45{,}000 $\checkmark$. \; Step 5: Match options: H: 15\% $\checkmark$, \$2{,}775 $\checkmark$. \textbf{Answer: H} \\
\bottomrule
\end{tabular}
\caption{Matched treatment vs.\ control traces on the same in-distribution question (both correct). The two arms share the same three-step derivation; the control then re-derives the already-computed \$2{,}775 three more times. Control text lightly condensed (``\ldots'') to fit; the redundant re-derivations are verbatim in structure. The conciseness is removal of repetition, not of reasoning.}
\label{fig:example}
\end{figure*}

\section{Further Properties of the Distillation Apparatus}
\label{app:apparatus}
These results (summarized in \S\ref{sec:apparatus-more}) characterize the distillation as a compression mechanism. They bear on the multilingual-efficiency reading of the fertility phenomenon and are not required for the paper's faithfulness result.

\begin{figure}[h]
\centering
\includegraphics[width=0.98\columnwidth]{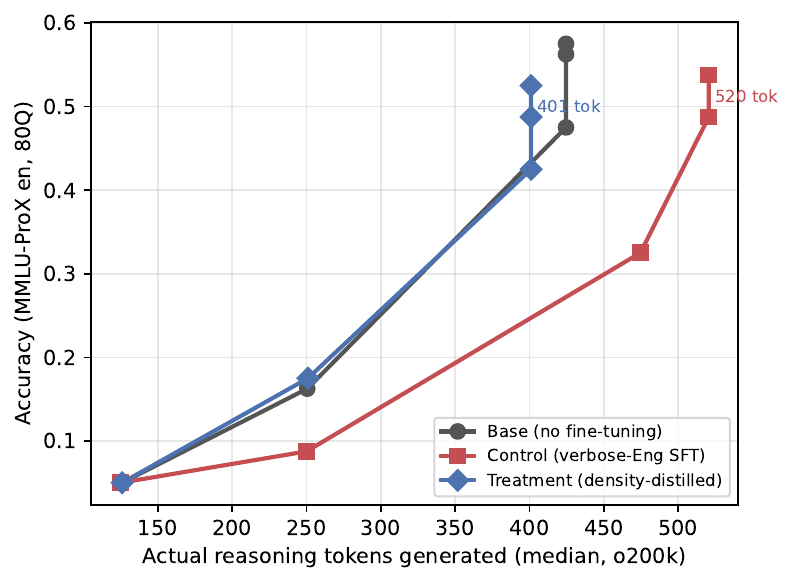}
\caption{Accuracy vs.\ actual reasoning tokens generated (MMLU-ProX en, 80Q; budget swept over $\{128,\dots,2048\}$). The treatment lies left of the verbose control and near the untuned base on this small sweep; the protocol-matched 500-question comparison (\S\ref{sec:base-comparison}) shows no efficiency--accuracy advantage over the base.}
\label{fig:frontier}
\end{figure}

\paragraph{Token-efficiency frontier.} On the original 80-question budget sweep, the treatment lies left of the verbose control and near the untuned base (Figure~\ref{fig:frontier}). The protocol-matched 500-question comparison in \S\ref{sec:base-comparison} shows no efficiency--accuracy advantage over the base.

\paragraph{Data-efficiency and cross-student transfer.} The effect saturates early: on nested subsets ($N \in \{200,450,898\}$, seed 42) output conciseness is flat within noise ($393/375/404$ tokens on the 80Q scaling set), so $\sim$200 traces suffice. Transfer beyond the Qwen2.5-7B student (same 898 traces, fixed hyperparameters; Table~\ref{tab:students}): the \emph{direction} holds for a smaller Qwen ($+9.4\%$, $+1.3$pp accuracy) but the magnitude decays, and for cross-family Llama-3.1-8B the conciseness gain shrinks to $+4.7\%$ \emph{and} accuracy drops $\sim$10pp (the McNemar's non-rejection is an underpowered 80Q artifact, $b{=}10$/$c{=}18$; we read it as a genuine cross-family cost, not parity). The method thus transfers in kind but is strongest in-family.

\begin{table}[h]
\centering
\small
\setlength{\tabcolsep}{4pt}
\resizebox{\columnwidth}{!}{%
\begin{tabular}{@{}lccc@{}}
\toprule
Student & Concise.\ & Acc.\ $\Delta$ & McNemar $p$ \\
\midrule
Qwen2.5-7B (in-fam.) & $+26\%$\textsuperscript{a} & $+0.7$pp & 1.0 \\
Qwen2.5-3B (smaller) & $+9.4\%$ & $+1.3$pp & 1.0 \\
Llama-3.1-8B (cross-fam.) & $+4.7\%$ & $-10.0$pp & 0.18 \\
\bottomrule
\end{tabular}%
}
\caption{Cross-student transfer. Conciseness is the paired reduction (all three significantly shorter, Wilcoxon $p<0.005$; none degenerate). \textsuperscript{a}7B is the 154Q in-dist figure; 3B/8B are on the 80Q scaling set.}
\label{tab:students}
\end{table}

\section{Reasoning-Language Screen (Full)}
\label{app:screen}

The screen computes, per model and target language, the mean fraction of alphabetic reasoning-trace characters falling in the target language's expected Unicode block ($\%$tgt), and the fraction of that model's traces that are at least $70\%$ in-script ($\geq$70 frac), over 30 traces per cell (MMLU-ProX, temperature 0). A model is flagged an in-language reasoner for a language only when it reasons in-script robustly (verdict \textsc{in-language}: $\geq$70\% of traces are $\geq$70\% target-script). Table~\ref{tab:screen} gives the full screen. Two families reason in-script all the way through the extreme-fertility regime (Telugu, $\approx 7\times$): Llama-3.3-70B and Mistral-Large-3. Qwen3-32B clears the gate at Arabic ($0.90$) but drifts below it from Thai onward ($0.63$/$0.60$/$0.63$ for Th/Hi/Te), so it contributes an Arabic-scoped replication only. Claude Haiku-4.5 reaches through Hindi. Each model enters a quality-parity statement only for the languages where it passes the gate. DeepSeek-R1/V3.2, Magistral-Small, and Gemma-3 reason in English regardless of prompt language and are excluded entirely; several others (larger Qwen3, Llama-4-Maverick) reason in-script at low fertility but drift as fertility rises (a ``fertility cliff''), and are scoped accordingly.

\begin{table}[h]
\centering
\small
\setlength{\tabcolsep}{4pt}
\begin{tabular}{@{}lcccc@{}}
\toprule
 & Ar & Th & Hi & Te \\
Model & (1.6$\times$) & (2.6$\times$) & (4.5$\times$) & (7.0$\times$) \\
\midrule
llama3.3-70b     & 1.00 & 0.97 & 1.00 & \textbf{1.00} \\
mistral-large-3  & 0.93 & 0.80 & 0.83 & \textbf{0.73} \\
qwen3-32b        & 0.90 & 0.63 & 0.60 & \textbf{0.63} \\
command-a-reason.\ & 0.89 & 0.57 & 0.83 & \textbf{0.77} \\
\midrule
claude-haiku-4-5 & 0.97 & 0.83 & 0.75 & 0.37 \\
qwen3-next-80b   & 0.60 & 0.93 & 0.50 & 0.13 \\
llama4-maverick  & 0.77 & 0.60 & 0.20 & 0.30 \\
claude-opus-4-5  & 0.77 & 0.00 & 0.53 & 0.13 \\
claude-sonnet-4-6& 0.67 & 0.40 & 0.40 & 0.30 \\
qwen3-235b       & 0.27 & 0.55 & 0.07 & 0.00 \\
\midrule
deepseek-v3.2    & 0.10 & 0.17 & 0.00 & 0.00 \\
magistral-small  & 0.00 & 0.00 & 0.00 & 0.00 \\
gemma-3-27b      & 0.00 & 0.00 & 0.00 & 0.00 \\
deepseek-r1      & 0.00 & 0.00 & 0.00 & 0.00 \\
\bottomrule
\end{tabular}
\caption{Reasoning-language screen: fraction of traces $\geq$70\% in target script ($\geq$70 frac), by model and target language. The $\geq$0.70 gate is applied \emph{per cell}: a model enters a parity claim only for the languages where its value clears 0.70. Parenthesized fertilities are representative Qwen-tokenizer values on FLORES-200 (Ar 1.6, Th 2.6, Hi 4.5, Te 7.0); fertility is tokenizer-specific and varies across the listed families (e.g.\ Command-A: Ar 1.5, Th 4.7, Hi 3.2, Te 8.0). Only Llama-3.3-70B, Mistral-Large-3, and Command-A clear the gate at Telugu; Qwen3-32B (top block) clears it only at Arabic and is Arabic-scoped. Middle block = fertility-dependent drift; bottom = think-in-English. 30 traces/cell.}
\label{tab:screen}
\end{table}

\section{Reproducibility}
\label{app:repro}

All distillation arms share the base model and QLoRA SFT configuration below; only the SFT target traces differ across arms.

\subsection{Auxiliary Models (Pinned)}
Every model that shapes an SFT target or a reported metric is fixed to a specific released version. Back-translation of source traces: \textbf{Claude Haiku-4.5} (version 2025-10-01) for the single-translator pass, and the generating teacher itself (Llama-3.3-70B-Instruct; Mistral-Large-3) for the self-translation pass. Blind redundancy-rubric judge: \textbf{Claude Sonnet-4.6}. All models were accessed through a hosted inference API; all auxiliary calls use temperature 0.

\subsection{Base Model and Hardware}
Base model: Qwen/Qwen2.5-7B-Instruct (all arms). Hardware: a single commodity 24--48\,GB datacenter GPU (type varied with capacity). Serving/eval uses HuggingFace \texttt{transformers} \texttt{.generate()} (not vLLM, which segfaults on this stack) with \texttt{peft} adapter attach. Pinned versions: \texttt{transformers==4.49.0}, \texttt{trl==0.15.2}, \texttt{peft==0.14.0}, \texttt{bitsandbytes}, \texttt{torch 2.5.1+cu124}, \texttt{accelerate}, \texttt{datasets}, \texttt{tiktoken}.

\begin{table}[h]
\centering
\small
\caption{QLoRA SFT configuration (identical across all trained arms).}
\label{tab:qlora}
\resizebox{\columnwidth}{!}{%
\begin{tabular}{ll}
\toprule
Setting & Value \\
\midrule
Quantization & 4-bit NF4, double-quant \\
Compute dtype & bfloat16 \\
LoRA rank $r$ / $\alpha$ / dropout & 16 / 32 / 0.05 \\
Target modules & q,k,v,o,gate,up,down\_proj \\
Epochs & 3 \\
Learning rate & $1\times10^{-4}$ \\
LR schedule / warmup & cosine / 0.05 \\
Effective batch size & $\sim$16 \\
\quad (per-device $\times$ grad-accum) & (4 $\times$ 4; OOM halves) \\
Max seq length & 2048 \\
Grad checkpointing & on (non-reentrant) \\
Optimizer / weight decay & AdamW / 0.0 \\
Training seed & primary \{7,21,42\} \\
\bottomrule
\end{tabular}%
}
\end{table}

\begin{table}[h]
\centering
\small
\caption{Per-arm training sets. All arms use the configuration in Table~\ref{tab:qlora}.}
\label{tab:arms}
\setlength{\tabcolsep}{4pt}
\begin{tabular}{@{}l p{3.5cm} r@{}}
\toprule
Arm & Target traces & $N$ \\
\midrule
treatment & back-translated HF concise & 898 \\
control & native-English verbose & 898 \\
length-matched (F23) & native-Eng truncated to 221 tok at step bounds & 898 \\
\bottomrule
\end{tabular}
\end{table}

\paragraph{Treatment source provenance.} The 898 treatment traces break down by teacher as Llama-3.3-70B (301), Mistral-Large-3 (322), Claude Haiku-4.5 (181), Claude Sonnet-4.6 (94); and by source language as Arabic (222), Thai (184), Bengali (178), Hindi (162), Telugu (152). Back-translation is split between a single-translator Haiku-4.5 pass (541 traces) and a self-translation pass (357; each generating model, Llama-3.3-70B or Mistral-Large-3, translates its own trace). Sonnet-4.6 does not clear the strict $\geq$70\% in-script screen (\S\ref{sec:prereq}), so it contributes distillation targets but is excluded from the parity population; its 94 traces are lower-fertility (mostly Arabic/Bengali).

\begin{table}[h]
\centering
\small
\caption{Held-out evaluation datasets. All exclude training QIDs (verified zero overlap). QID = row index into \texttt{li-lab/MMLU-ProX} \texttt{en} test split.}
\label{tab:heldout}
\setlength{\tabcolsep}{4pt}
\begin{tabular}{@{}llr@{}}
\toprule
Set & Source / format & $N$ \\
\midrule
in-dist (primary) & MMLU-ProX en, 10-opt & 500 \\
OOD (primary) & ARC-Challenge, 4-opt & 500 \\
in-dist pilot & MMLU-ProX en subset & 154 \\
OOD pilot & ARC-Challenge subset & 120 \\
ablations & MMLU-ProX subset (s.\,18) & 80/154 \\
scaling sweep & MMLU-ProX subset (s.\,18) & 80 \\
\bottomrule
\end{tabular}
\end{table}

\subsection{Evaluation Decoding}
Greedy decoding (\texttt{do\_sample=False}, temperature/top\_p unset; deterministic). The three-seed 500-question treatment/control evaluations and the untuned-base comparison use the same 1024-new-token budget; the original 154-question pilot used 2048, and scaling sweeps vary over $\{128,256,512,1024,2048\}$. Batch 8 (main) / 4 (sweeps). \texttt{pad\_token\_id = eos\_token\_id}. System prompt (all arms and the untuned base): ``Solve the problem. Think step by step, then end your response with a line of exactly the form `Answer: X' where X is the option letter.'' Answer extraction reads the last \texttt{Answer:} marker (A--J or numeric, comma-grouping normalized). Reasoning length is measured in the model's own tokenizer; the reasoning span is the text before the final \texttt{Answer:} line.

\subsection{Teacher-Model Faithfulness by Language}
\label{app:teacher-faith}
We probe the two open \emph{teacher} models (\S\ref{sec:parity}) with the Lanham early-answering / truncation test \citep{lanham2023measuring}: the model is given the first $k\%$ of its own reasoning and forced to answer, for $k \in \{0,25,50,75,100\}\%$, per source language, on verbal-domain traces ($N{=}120$ parallel qids/lang, in-script gate $\geq$70\%; greedy decoding). This is the evidence behind the load-bearing claim in \S\ref{sec:parity}. The licensing criterion for ``load-bearing'' is that the within-model accuracy-vs-$k$ curve \textbf{climbs overall}: if accuracy rises as more of the model's own reasoning is revealed, the chain is doing work, whatever the base rate. Table~\ref{tab:teacher-faith} gives the full 5-point curves. Every in-script curve ends above its $k{=}0$ baseline at $k{=}100$, including the low-base-rate cases (Llama Telugu $0.36\to0.43\to0.58\to0.70\to0.95$; Bengali $0.41\to0.47\to0.64\to0.71\to0.76$). Three curves dip below their own baseline at $k{=}25$ before recovering, so the climb is not strictly monotone in every cell. Because the criterion is the within-model climb rather than an area-over-curve magnitude, this evidence does not depend on comparing the probe across models of different base rates.

\begin{table}[h]
\centering
\small
\setlength{\tabcolsep}{3pt}
\begin{tabular}{@{}ll ccccc c@{}}
\toprule
Model & Lang & \multicolumn{5}{c}{acc at $k{=}0/25/50/75/100$} & mono? \\
\midrule
\multirow{6}{*}{Llama-3.3}
 & en & 0.86 & 0.87 & 0.88 & 0.93 & 0.97 & \checkmark \\
 & ar & 0.82 & 0.84 & 0.87 & 0.91 & 0.95 & \checkmark \\
 & th & 0.84 & 0.87 & 0.91 & 0.93 & 0.98 & \checkmark \\
 & hi & 0.82 & 0.73 & 0.88 & 0.94 & 0.91 & $\sim$ \\
 & bn & 0.41 & 0.47 & 0.64 & 0.71 & 0.76 & \checkmark \\
 & te & 0.36 & 0.43 & 0.58 & 0.70 & 0.95 & \checkmark \\
\midrule
\multirow{6}{*}{Mistral-L3}
 & en & 0.83 & 0.89 & 0.88 & 0.91 & 0.99 & \checkmark \\
 & ar & 0.81 & 0.89 & 0.92 & 0.94 & 1.00 & \checkmark \\
 & th & 0.79 & 0.84 & 0.90 & 0.95 & 0.95 & \checkmark \\
 & hi & 0.77 & 0.82 & 0.89 & 0.93 & 0.99 & \checkmark \\
 & bn & 0.81 & 0.79 & 0.90 & 0.91 & 0.98 & $\sim$ \\
 & te & 0.83 & 0.80 & 0.85 & 0.89 & 0.96 & $\sim$ \\
\bottomrule
\end{tabular}
\caption{Teacher-model truncation curves by language (verbal domain, $N{=}120$ qids/lang, in-script only). Full accuracy-vs-$k$ curves; ``mono?'' flags a monotone climb ($\checkmark$) vs.\ a small mid-curve wiggle ($\sim$, $\leq0.09$). Every curve ends above its no-reasoning baseline: the within-model climb licenses ``load-bearing,'' so this evidence does not rely on comparing the probe across models of different base rates.}
\label{tab:teacher-faith}
\end{table}

\subsection{Round-Trip Content Reduction by Language}
\label{app:roundtrip}
The pooled $+15.4\%$ corrected content reduction of \S\ref{sec:roundtrip} is an average over five source languages spanning a $\sim$5$\times$ fertility range, so we break it out per language (both teachers pooled, $N{=}88$ per language, per-pair-mean aggregation matching the headline). Table~\ref{tab:roundtrip-lang} shows the corrected reduction ($\text{shorten}_{\text{HF}}-\text{shorten}_{\text{RT}}$) is positive in every cell (paired Wilcoxon on back-translated vs.\ round-trip lengths, $p<0.001$ each) and largest at the highest fertilities (Telugu, Thai), consistent with a content effect that grows with fertility rather than a translation artifact, which the English round-trip control ($\text{shorten}_{\text{RT}}$) holds near zero throughout.

\begin{table}[h]
\centering
\small
\setlength{\tabcolsep}{6pt}
\begin{tabular}{@{}l c ccc@{}}
\toprule
Lang & $N$ & $\text{shorten}_{\text{HF}}$ & $\text{shorten}_{\text{RT}}$ & corrected \\
\midrule
ar & 88 & $+13.7\%$ & $-2.3\%$ & $+16.0\%$ \\
th & 88 & $+18.1\%$ & $-1.2\%$ & $+19.4\%$ \\
hi & 88 & $+6.3\%$  & $-0.9\%$ & $+7.2\%$ \\
bn & 88 & $+10.2\%$ & $-3.9\%$ & $+14.1\%$ \\
te & 88 & $+22.1\%$ & $+1.5\%$ & $+20.6\%$ \\
\midrule
pooled & 440 & $+14.1\%$ & $-1.3\%$ & $+15.4\%$ \\
\bottomrule
\end{tabular}
\caption{Self-translation round-trip content reduction by source language (Llama-3.3-70B and Mistral-Large-3 pooled). $\text{shorten}_{\text{HF}}$ is the per-pair-mean shortening of a model's own high-fertility trace back-translated to English vs.\ its native-English trace; $\text{shorten}_{\text{RT}}$ is the same operation applied to native English (the control); ``corrected'' is their difference. Positive in every cell and largest at the highest fertilities (Telugu, Thai).}
\label{tab:roundtrip-lang}
\end{table}

\subsection{Data and Code Availability}
\label{app:availability}
Every input to our pipeline is publicly available, so the experiments can be reconstructed from the paper without any released artifact. Evaluation and source questions are drawn entirely from MMLU-ProX (\texttt{li-lab/MMLU-ProX}) and ARC-Challenge (\texttt{allenai/ai2\_arc}) on the HuggingFace Hub; no proprietary or institution-internal data is used. The distillation SFT sets are \emph{derived} from these public sources by a fully specified procedure: treatment targets are non-English reasoning traces (generated by the open teacher models named in \S\ref{sec:method}, on the public questions above) back-translated to English; control and length-matched targets are native-English reasoning over the same questions. The base and teacher models, the QLoRA configuration (Table~\ref{tab:qlora}), the per-arm training sets and fixed subsampling seeds (Table~\ref{tab:arms}), the held-out sets (Table~\ref{tab:heldout}), and the decoding settings above together specify the pipeline end-to-end. The in-distribution and OOD arms are each run at three fixed training seeds (\{7,21,42\}; \S\ref{sec:main},~\ref{sec:ood}) to quantify run-to-run variance; the remaining secondary arms are single-run. The OOD three-seed evaluation reuses the same seed-variance treatment/control adapters, evaluated on the 500-question ARC set.

\end{document}